\documentclass[lettersize,journal]{IEEEtran}
\usepackage{amsmath,amsfonts}
\usepackage{algorithmic}
\usepackage{algorithm}
\usepackage{array}
\usepackage[caption=false,font=normalsize,labelfont=sf,textfont=sf]{subfig}
\usepackage{textcomp}
\usepackage{stfloats}
\usepackage{url}
\usepackage{verbatim}
\usepackage{graphicx}
\usepackage{cite}
\usepackage{booktabs}
\usepackage{tabularx}
\usepackage{multirow}
\usepackage{placeins}
\begin{document}
\title{Spatiotemporal Synchronisation of an Onboard Multisensor System for Railway Perception and Mapping}

\author{Yiqing Liu$^{1}$, Zejing Xu$^{2}$, Mingze Liu$^{3}$, Siyuan Liu$^{4}$, Zinan Ni$^{1}$, Huike Zeng$^{6}$, Fan Zhang$^{8}$, Yang Ma$^{7}$, Zhengjiao Li$^{3}$, Jiaqi Ye$^{1}$, Ruipeng Gao$^{5}$, Dan Tao$^{2}$, Mani Entezami$^{1}$, Jiang Liu$^{3}$, Edward Stewart$^{1}$, Huayu Duan$^{3*}$, Ning Zhao$^{1*}$ 
\thanks{$^{1}$Yiqing Liu, Zinan Ni, Jiaqi Ye, Mani Entezami, Edward Stewart and Ning Zhao are with School of Engineering, University of Birmingham, Birmingham B15 2TT, UK
        {\tt\small YXL1995@student.bham.ac.uk, zinan.ni.92@gmail.com, j.ye@bham.ac.uk, m.entezami@bham.ac.uk, e.j.c.stewart@bham.ac.uk, n.zhao@bham.ac.uk}}
\thanks{$^{2}$Zejing Xu, Dan Tao are with School of Electronic and Information Engineering, Beijing Jiaotong University, Beijing, 100044, China
        {\tt\small 25115041@bjtu.edu.cn, dtao@bjtu.edu.cn}}
\thanks{$^{3}$Mingze Liu, Huayu Duan, Zhengjiao Li, Jiang Liu are with School of Automation and Intelligence, Beijing Jiaotong University, Beijing, 100044, China
        {\tt\small 26110036@bjtu.edu.cn, hyduan@bjtu.edu.cn, lizhj@bjtu.edu.cn, jiangliu@bjtu.edu.cn}} 
\thanks{$^{4}$Siyuan Liu is with Ulanqab Lituo Railway Service Co., Ltd., Ulanqab, Inner Mongolia, China
        {\tt\small siyuan.liu.9503@gmail.com}} 
\thanks{$^{5}$Ruipeng Gao is with School of Cyberspace Science and Technology, Beijing Jiaotong University, Beijing, China
        {\tt\small rpgao@bjtu.edu.cn}} 
\thanks{$^{6}$Huike Zeng is with the National Key Laboratory of Green and Long-Life Road Engineering in Extreme Environment, Shenzhen University, Shenzhen 518060, China
        {\tt\small 202220819@mail.sdu.edu.cn}} 
\thanks{$^{7}$Yang Ma is with London South Bank University, London, SE1 0AA, United Kingdom
        {\tt\small Yang.ma@lsbu.ac.uk}}
\thanks{$^{8}$Fan Zhang is with Universiti Teknologi Malaysia, 81310 Johor Bahru, Johor, Malaysia
        {\tt\small zhangfanreplicant@student.usm.my}} 
        }

\maketitle

\begin{abstract}
This paper presents a locomotive-mounted multisensor system for railway perception and mapping. The system associates camera, LiDAR, inertial and navigation measurements by timestamp and registers them in the Livox Avia LiDAR frame. The acquisition computer synchronises the camera and LiDAR clocks to a global navigation satellite system time reference using the Precision Time Protocol. Timestamps from the independently timed navigation unit are converted to Coordinated Universal Time for data association. A robot arm positions a checkerboard for camera intrinsic calibration, and scan matching aligns the two LiDARs. The nominal rail gauge constrains the initial LiDAR–camera transformation. LightCalibNet, a network with 1.65 million parameters, refines this transformation using multiscale cross-modal matching and confidence-weighted geometric optimisation. On KITTI and OSDaR23, we evaluated the network with initial perturbations of up to 0.5 m per translation component and 5° per rotation-vector component. The mean absolute translation errors, averaged over the three axes, were 0.57 and 1.72 cm, respectively. The corresponding mean absolute errors across the three relative Euler angles were 0.04° and 0.09°. Field trials on a heavy-haul locomotive covered approximately 15 km. Across three 60-s intervals, the 95th-percentile absolute timestamp differences were below 2.4 ms for camera and LiDAR observations paired with the Avia inertial measurements and ranged from 43.3 to 47.8 ms for camera–LiDAR pairs. The aligned measurements were used to reconstruct a dense coloured point-cloud map of the railway corridor.
\end{abstract}


\vspace{1em}

\section{Introduction}\label{sec:introduction}
\IEEEPARstart{T}{he} increasing digitalisation of railway systems is driving the development of intelligent control and autonomous train operation. Early and reliable forward perception is essential for operational safety~\cite{wei2020segmented,dominguez2025longrange}. Onboard systems must provide timely information about conditions within the clearance envelope, potential obstacles, and the train's own position to support driver assistance and automated operation~\cite{tagiew2023osdar23}. Cameras and light detection and ranging (LiDAR) sensors provide complementary appearance and geometric information for obstacle detection, scene understanding, and reconstruction of the railway environment ahead~\cite{wang2021camera,liu2022lightweight,tang2024realtime}. Inertial measurement units (IMUs) support motion estimation, while global navigation satellite system (GNSS) receivers provide absolute positioning and a common time reference. Fusing these heterogeneous measurements requires consistent temporal association and representation in compatible coordinate frames. During train motion, temporal misalignment and errors in inter-sensor extrinsic parameters can displace projected points or map image appearance onto incorrect geometry, degrading the quality of the data used for perception and mapping.

Meeting these requirements in an onboard railway system presents two related challenges. First, heterogeneous sensing devices rely on local clock systems and operate at different sampling rates. Differences in clock offsets and drift can introduce temporal inconsistencies across sensor measurements. A common time reference and clock synchronisation mechanism are therefore required to provide a consistent temporal basis for measurement association and multisensor fusion. Second, spatial registration requires calibrated camera intrinsics and a consistent chain of inter-sensor transformations. Railway geometry can assist extrinsic initialisation, but the incomplete constraints provided by locally parallel rails and uncertainty in cross-modal correspondences motivate refinement using additional scene information. Maintaining these temporal and spatial relationships across sensor installation and redeployment also requires repeatable calibration procedures and clearly defined timestamp and coordinate conventions.

Previous studies have demonstrated multisensor integration in operational railway environments~\cite{garcia2023gnss,tagiew2023osdar23}. Temporal alignment studies have addressed clock synchronisation and acquisition offsets, recognising that synchronised clocks do not necessarily imply coincident measurement instants~\cite{rehder2016general,tan2026spatiotemporal}. View-selection guidance and robot-assisted acquisition have reduced manual effort in camera calibration~\cite{peng2019calibration,ao2021unified}, while CalibNet and LCCNet have enabled automatic LiDAR--camera extrinsic estimation~\cite{iyer2018calibnet,lv2021lccnet}. These advances address key components of a sensing system, but coordinating hardware integration, measurement association, and multi-device calibration remains a practical deployment challenge.

The main contributions of this paper are as follows:
\begin{enumerate}
\item \textbf{A GNSS-based multisensor alignment framework.} The proposed onboard framework combines GNSS-referenced PTP clock synchronisation, timestamp-based data association, and sensor-coordinate registration for railway perception and mapping. The framework defines consistent temporal and spatial relationships among camera, LiDAR, inertial, and navigation measurements.

\item \textbf{A lightweight calibration network for onboard systems.} LightCalibNet is a lightweight LiDAR--camera calibration network intended for onboard deployment. With approximately 1.65 million parameters, the network refines coarse extrinsic estimates through multiscale cross-modal matching and confidence-weighted geometric optimisation. Its extrinsic estimates also provide a basis for monitoring changes in relative sensor mounting poses during operation through repeated estimation and comparison with a reference calibration.

\item \textbf{Public-dataset evaluation and railway deployment.} LightCalibNet was evaluated on the KITTI and OSDaR23 test sets using the same distribution of initial extrinsic perturbations. The sensing system was deployed on a heavy-haul locomotive along a route of approximately 15~km. The field evaluation quantified timestamp differences between paired measurements over three 60-s intervals. Registered point clouds and LiDAR projections onto camera images provided qualitative evidence of spatial consistency. The aligned measurements were used to reconstruct a dense coloured map of the railway corridor.
\end{enumerate}
\section{Related Work}\label{sec:related_work}

\subsection{Onboard Multi-Sensor Systems}\label{subsec:related_systems}
Existing onboard multi-sensor systems are primarily used for environmental perception, localisation, and automated train operation, supporting the development of digital railway systems. Publicly supported research and innovation efforts, including Shift2Rail~\cite{kahl2018shift2rail}, Railenium~\cite{abid2024railcloud}, and Digitale Schiene Deutschland (Digital Rail for Germany)~\cite{tagiew2023osdar23}, have promoted this development. GNSS receivers and inertial navigation systems (INSs) are commonly integrated for train localisation~\cite{CAI202347}. Cameras, LiDAR, and radar provide observations for environmental perception. Applications include railway signal detection~\cite{WANG2026105653}, intrusion detection~\cite{11598860}, and train ego-path detection~\cite{laurent2024train}. These sensors also contribute to train localisation. Hoang~\cite{11483049} fused LiDAR, IMU, and GPS measurements to classify rail points and identify their corresponding rail side for automatic train operation (ATO). Wortmann et al.~\cite{11174496} combined LiDAR-based landmark matching with odometry for precise rail localisation without additional trackside infrastructure. Onboard platforms increasingly combine multiple sensing modalities to support these tasks. OSDaR23 integrates RGB and infrared cameras, LiDARs, radar, and navigation sensors, and makes the recorded data publicly available for railway perception research~\cite{tagiew2023osdar23}. RailLoMer-V combines LiDAR, vision, inertial measurements, GNSS, and wheel odometry for rail-vehicle localisation and mapping~\cite{wang2022raillomerv}.

\subsection{Multi-Sensor Temporal Synchronisation}\label{subsec:related_temporal}
Reliable fusion of measurements from multiple devices requires temporal synchronisation. Temporal consistency involves acquisition control, clock synchronisation, and measurement association. Hardware-triggered systems directly coordinate sampling events: Long et al.~\cite{long2022unifying} synchronised stereo cameras and LiDAR using TTL/PPS signals, whereas VersaVIS supports synchronised multi-camera and IMU acquisition~\cite{tschopp2020versavis}. Such designs require compatible triggering interfaces. IEEE 1588 Precision Time Protocol (PTP) instead synchronises networked device clocks through timestamp exchange~\cite{ieee2019ptp}. A shared clock does not enforce simultaneous camera exposure and LiDAR acquisition. In railway applications, Tan et al.~\cite{tan2026spatiotemporal} combined PTP with timestamp-based LiDAR--camera association, while identifying residual inconsistencies caused by finite scan duration during motion.

Post-acquisition association relates observations through timestamp matching, interpolation, or resampling; Rail-VIVID provides a railway example of associating vibration, vision, and positioning measurements~\cite{ma2026railvivid}. Temporal calibration additionally estimates unknown measurement-time offsets. Furgale et al.~\cite{furgale2013unified} and Rehder et al.~\cite{rehder2016general} jointly estimated temporal offsets and spatial transformations, while Multical extended joint calibration to multiple IMUs, cameras, and LiDARs~\cite{zhi2022multical}. Clock agreement and measurement-time correspondence therefore require separate evaluation, motivating checks of internal timestamp consistency and alignment between independently recorded perception and navigation modules.

\subsection{Multi-Sensor Spatial Calibration}\label{subsec:related_spatial}
Reliable fusion of measurements from multiple devices requires calibration of sensor intrinsics and transformations between coordinate frames. Zhang's planar method provides a widely used basis for camera intrinsic calibration~\cite{zhang2000flexible}. Calibration Wizard guides informative viewpoint selection~\cite{peng2019calibration}, whereas Ao et al.~\cite{ao2021unified} learned robot-arm motions for automated visual--inertial calibration-data collection. For point-cloud registration, iterative closest point (ICP) alternates between nearest-point correspondence estimation and rigid transformation updates~\cite{besl1992method}. Generalized ICP (GICP) incorporates local surface covariances from both point clouds into a probabilistic registration framework~\cite{segal2009generalized}. For LiDAR--camera extrinsics, target-based methods obtain explicit geometric correspondences from dedicated calibration objects~\cite{grammatikopoulos2022effective}, although deployment requires suitable target visibility. Targetless methods exploit scene information: Pandey et al.~\cite{pandey2015automatic} maximised mutual information, and Koide et al.~\cite{10160691} combined learned correspondence matching and RANSAC initialisation with direct registration. Their effectiveness depends on informative scene content and reliable cross-modal constraints.

Learning-based methods offer an alternative for estimating extrinsic corrections. CalibNet uses geometric and photometric consistency for self-supervised estimation~\cite{iyer2018calibnet}, while LCCNet estimates corrections from an initial calibration using a cross-modal cost volume~\cite{lv2021lccnet}. KFCalibNet uses a KansFormer-based architecture with multihead attention to associate image and point-cloud features for extrinsic regression~\cite{xu2025kfcalibnet}. Their deployment requires consideration of initialisation range, calibration accuracy, and computational cost. Railway geometry provides additional constraints: Kudo et al.~\cite{kudo2024sensor} used detected rails as natural calibration references. Such constraints can support initialisation before scene-based refinement.

Building on these studies, the present work integrates GNSS-referenced timing, automated intrinsic calibration, dual-LiDAR registration, and rail-initialised LightCalibNet refinement within a locomotive-mounted perception--navigation platform to relate heterogeneous observations through explicit temporal associations and coordinate transformations.
\section{Onboard System Overview}\label{sec:system_overview}
\begin{figure*}[!ht]
    \centering
    \includegraphics[width=0.9\textwidth]{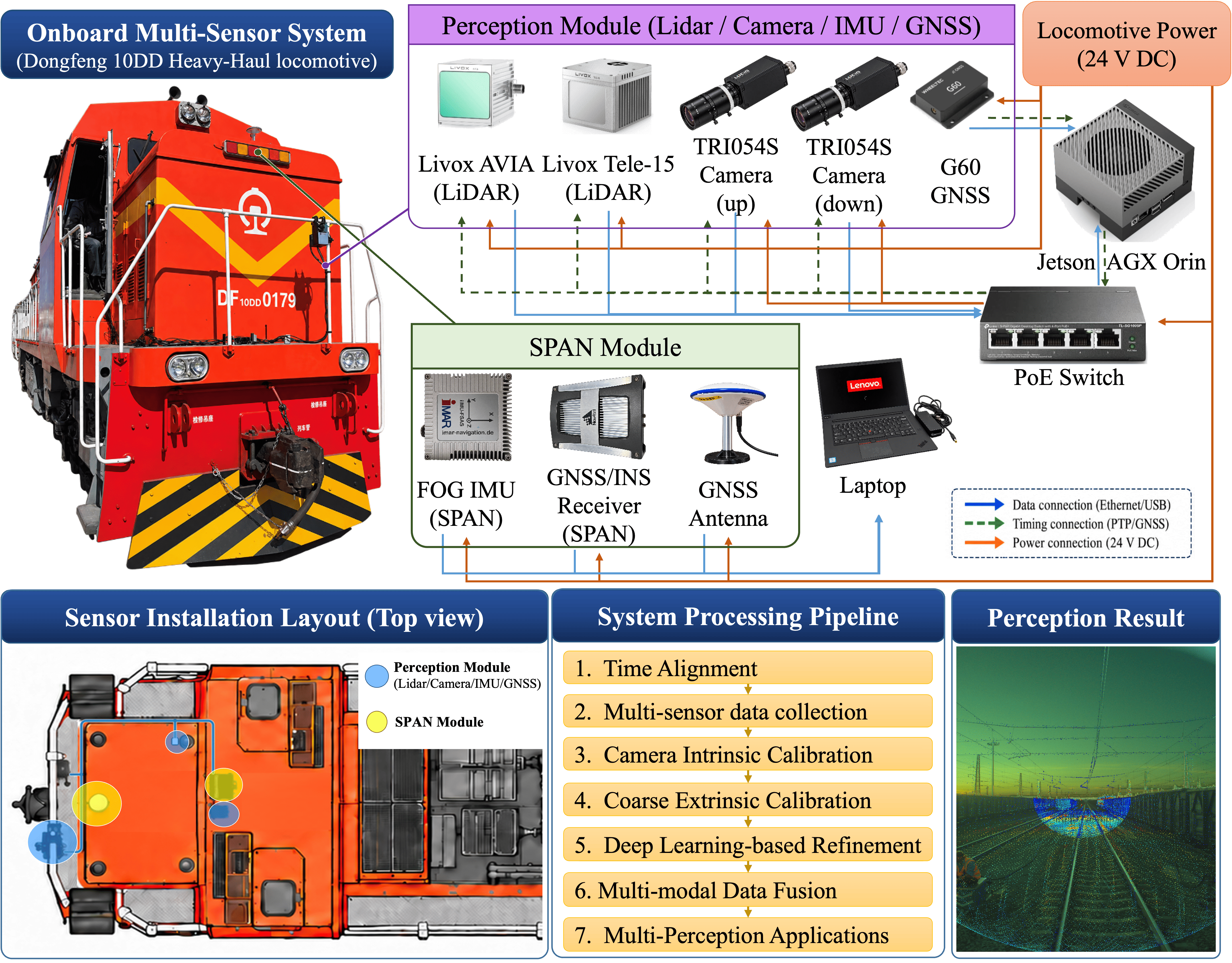}
    \caption{Overview of the onboard multi-sensor railway system. The upper part shows the perception module, SPAN navigation module, and their acquisition, timing, and power connections. Blue, dashed green, and orange lines denote data, timing, and power connections, respectively. The lower part shows the top-view sensor installation layout, system processing workflow, and an example of fused perception.}
    \label{fig:system_overview}
\end{figure*}

Fig.~\ref{fig:system_overview} shows the multi-sensor onboard platform, which comprises a perception module and a SPAN navigation module. The perception module integrates Livox Avia and Tele-15 LiDARs with embedded IMUs, two LUCID TRI054S cameras, and a G60 GNSS receiver. The LiDARs and cameras connect to an NVIDIA Jetson AGX Orin through a PoE Ethernet switch, while the G60 connects directly to the Jetson. The SPAN module consists of a GNSS/INS receiver, an IMU, and a GNSS antenna, with navigation and inertial measurements recorded on a laptop.

The system uses GNSS-referenced timing to establish a common temporal basis for multisensor measurements. The Jetson synchronises the perception LiDAR and camera clocks to the G60-derived time reference through PTP, whereas SPAN retains its own receiver-generated GNSS timestamps outside this PTP domain. Time-scale conversion and timestamp-based measurement association are described in Section~\ref{sec:temporal_synchronisation}.

The Avia frame, $\mathcal{F}_A$, serves as the common spatial reference. Calibrated intersensor transformations and fixed mounting relationships relate the perception and navigation measurements to this frame. The corresponding calibration and coordinate-registration procedures are presented in Section~\ref{sec:spatial_calibration}. Together, these temporal and spatial relationships provide the basis for multimodal fusion, railway perception, and mapping.

\section{GNSS-Based Temporal Synchronisation}\label{sec:temporal_synchronisation}
The temporal alignment framework establishes a GNSS-referenced time base for the heterogeneous sensing devices shown in Fig.~\ref{fig:system_overview}. Clock synchronisation, time-scale conversion, and timestamp-based measurement association are treated as distinct operations. PTP provides a common clock reference for the perception sensors, while SPAN measurements retain their receiver-generated GNSS timestamps and are represented on the same UTC-based epoch for association. An optional IMU-based procedure is formulated for estimating residual offsets between the two timing paths.

\subsection{PTP Clock Synchronisation}\label{subsec:gnss_time_distribution}
The G60 provides the GNSS reference used by \texttt{chrony} to discipline the Jetson system clock. In the grandmaster configuration, \texttt{phc2sys} disciplines the Ethernet PTP hardware clock (PHC) from the GNSS-disciplined system clock, with the UTC-to-PTP time-scale offset handled according to the configured PTP time properties. The Jetson operates as the PTP grandmaster and distributes timing to the two LiDARs and two cameras through \texttt{ptp4l}. GNSS reception and host-clock status are checked before acquisition, and large initial offsets are corrected before recording. The synchronisation processes remain active throughout ROS acquisition. SPAN operates outside this PTP domain and retains its independent GNSS-referenced timing.

\subsection{UTC Representation and Optional Residual Offset Estimation}\label{subsec:utc_imu_alignment}
Perception and SPAN measurement timestamps are expressed on a common UTC-based epoch. Perception timestamps are interpreted according to the sensor and driver definitions, applying time-scale conversion only where required. SPAN GPS timestamps are converted using the applicable GPS-to-UTC offset and the measurement-time fields of the recorded logs~\cite{novatel2015spanoem6}. Recording times are retained separately rather than substituted for measurement timestamps. Timestamp resets and gaps delimit continuous analysis intervals. Invalid timestamps and repeated copies of the same observation are excluded from processed streams; distinct messages sharing an epoch are not treated as duplicate observations solely because their timestamps coincide. For G60 continuity analysis, messages are grouped by epoch, while raw message counts are retained separately.

An optional residual-offset estimation procedure uses the Avia embedded IMU and the SPAN IMU, assuming a constant offset within each analysis interval. Angular increments are converted to angular velocities using the corresponding integration intervals where necessary. The angular velocities are expressed in $\mathcal{F}_{A}$ using the rotational components of the spatial relationships in Section~\ref{sec:spatial_calibration}. Let $\widetilde{\boldsymbol{\omega}}_{P}^{A}$ and $\widetilde{\boldsymbol{\omega}}_{S}^{A}$ denote the mean-removed angular velocities of the perception and SPAN IMUs, respectively. Taking perception timing as the reference, a candidate additive correction to SPAN timestamps is defined by
\begin{equation}
\widehat{\delta}=\operatorname*{arg\,min}_{\delta\in\mathcal{D}}\sum_{i\in\mathcal{I}}\left\|\widetilde{\boldsymbol{\omega}}_{P}^{A}(t_i)-\widetilde{\boldsymbol{\omega}}_{S}^{A}(t_i-\delta)\right\|_{2}^{2},
\label{eq:imu_temporal_offset}
\end{equation}
where $\mathcal{D}$ is a bounded search interval around the UTC-based alignment. The fixed index set $\mathcal{I}$ includes only samples with valid interpolation support for every candidate offset in $\mathcal{D}$. Interpolation is restricted to continuous intervals and does not cross timestamp resets or gaps. An estimate is accepted only when the interval provides sufficient angular excitation and an unambiguous minimum.

For an accepted estimate, the corrected SPAN timestamps within the corresponding interval are $\bar{t}_{j}^{S}=t_{j,\mathrm{UTC}}^{S}+\widehat{\delta}$, while perception UTC timestamps remain unchanged. This sign convention associates a perception observation at $t_i$ with the SPAN signal at its uncorrected timestamp $t_i-\widehat{\delta}$. The correction is applied to navigation records only when they share the verified IMU measurement time base. Original timestamps and any applied corrections are retained separately. If no estimate is accepted, UTC-converted timestamps are retained without asserting that the residual offset is zero. The field timestamp-association results reported in this study use recorded header timestamps without an additional residual shift; the optional IMU-based correction stage is not quantitatively evaluated.

\subsection{Timestamp-Based Data Association}\label{subsec:timestamp_association}
Clock synchronisation does not impose simultaneous camera exposures or eliminate the finite acquisition interval of a LiDAR scan~\cite{tan2026spatiotemporal}. Measurements are therefore associated using their UTC-based timestamps after any accepted residual correction. Let $Q$ and $S$ denote a query stream and a reference stream, respectively, in the following association rule. For a query measurement with timestamp $\bar{t}_{i}^{Q}$, the nearest valid reference observation is selected subject to
\begin{equation}
\begin{aligned}
j^{*}&=\operatorname*{arg\,min}_{j\in\mathcal{V}_{S}}\left|\bar{t}_{j}^{S}-\bar{t}_{i}^{Q}\right|,\\
\left|\bar{t}_{j^{*}}^{S}-\bar{t}_{i}^{Q}\right|&\leq\varepsilon_{Q,S},
\end{aligned}
\label{eq:temporal_association}
\end{equation}
where $\mathcal{V}_{S}$ contains valid reference observations within the relevant continuous interval. A finite $\varepsilon_{Q,S}$ defines a gated association, whereas $\varepsilon_{Q,S}=+\infty$ denotes nearest-neighbour association without a separation threshold. Queries without valid reference coverage or eligible matches are excluded from the associated set. Independent nearest-neighbour selection permits a reference observation to be used by multiple queries; observation identifiers are retained to track unmatched queries and repeated use. This formulation covers both camera-to-LiDAR association and association of sensor measurements with the Avia IMU reference. The signed difference $\Delta t_i^{Q,S}=\bar{t}_{j^{*}}^{S}-\bar{t}_{i}^{Q}$ measures pairing separation; it does not independently quantify PTP clock error, physical sampling synchrony, or processing latency.
\section{Railway-Specific Spatial Calibration}\label{sec:spatial_calibration}
\begin{figure*}[!t]
\centering
\includegraphics[width=\textwidth]{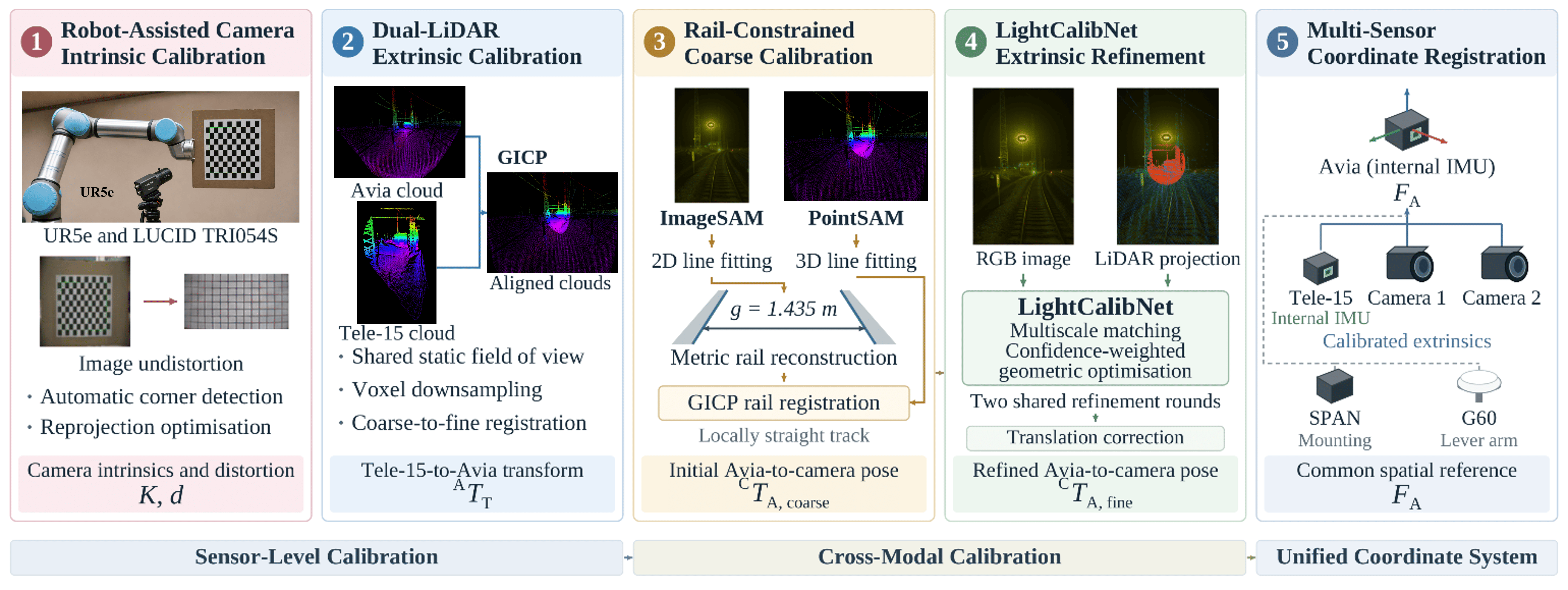}
\caption{Railway-specific spatial calibration and registration to the Avia reference frame.}
\label{fig:Spatial_framework}
\end{figure*}

Fig.~\ref{fig:Spatial_framework} summarises the spatial calibration workflow, with the Avia frame, $\mathcal{F}_{A}$, as the common spatial reference. Camera intrinsic calibration and dual-LiDAR registration precede rail-constrained initialisation and LightCalibNet refinement. Calibrated extrinsic parameters and fixed mounting relationships connect the remaining sensor frames. Throughout this section, ${}^{a}\mathbf{T}_{b}$ maps coordinates from frame $\mathcal{F}_{b}$ to frame $\mathcal{F}_{a}$.

\subsection{Robot-Assisted Camera Intrinsic Calibration}\label{subsec:robot_intrinsic_calibration}
A UR5e arm controlled through \texttt{ros\_control}~\cite{chitta2017ros_control} moves a checkerboard through different distances and orientations while the camera remains fixed. Images with incomplete corner detections are rejected, and 30 valid views are retained per camera configuration. Robot motion automates target placement, while the calibration criterion is image reprojection error. Zhang's method~\cite{zhang2000flexible} initialises the intrinsic matrix $\mathbf{K}$ and distortion coefficients $\mathbf{d}$, which are jointly refined with the checkerboard poses $(\mathbf{R}_{v},\mathbf{t}_{v})$ by minimising
\begin{equation}
E=\sum_{v=1}^{30}\sum_{k=1}^{N}\left\|\mathbf{u}_{vk}-\pi_{\mathbf{K},\mathbf{d}}\left(\mathbf{R}_{v}\mathbf{X}_{k}+\mathbf{t}_{v}\right)\right\|_{2}^{2},
\label{eq:intrinsic_reprojection}
\end{equation}
where $\mathbf{X}_{k}$ and $\mathbf{u}_{vk}$ are the checkerboard coordinates and detected image position of corner $k$, respectively, $N$ is the number of corners, and $\pi_{\mathbf{K},\mathbf{d}}$ includes lens distortion. Each camera configuration is calibrated independently.

\subsection{Dual-LiDAR Extrinsic Calibration}\label{subsec:lidar_lidar_calibration}
The Tele-15 point cloud is registered to the Avia point cloud using generalised iterative closest point (GICP)~\cite{segal2009generalized}. Point clouds within the shared field of view are voxel-downsampled, and a mounting-based transformation provides the initial estimate. For a Tele-15 point $\mathbf{p}_{i}^{T}$ and its current Avia correspondence $\mathbf{q}_{j}^{A}$, the registration residual is
\begin{equation}
\mathbf{r}_{ij}=\mathbf{R}\mathbf{p}_{i}^{T}+\mathbf{t}-\mathbf{q}_{j}^{A}.
\label{eq:dual_lidar_residual}
\end{equation}
GICP estimates the relative pose by minimising
\begin{equation}
(\widehat{\mathbf{R}},\widehat{\mathbf{t}})=\operatorname*{arg\,min}_{\mathbf{R}\in\mathrm{SO}(3),\,\mathbf{t}\in\mathbb{R}^{3}}\sum_{(i,j)\in\mathcal{C}}\mathbf{r}_{ij}^{\mathsf{T}}\mathbf{\Sigma}_{ij}^{-1}\mathbf{r}_{ij},
\label{eq:dual_lidar_gicp}
\end{equation}
where $\mathbf{\Sigma}_{ij}=\mathbf{C}_{j}^{A}+\mathbf{R}\mathbf{C}_{i}^{T}\mathbf{R}^{\mathsf{T}}$ combines the regularised local covariance matrices of the target and transformed source points. The correspondence set $\mathcal{C}$ is updated iteratively using the current transformation, with pairs beyond the correspondence-distance threshold excluded. The resulting ${}^{A}\mathbf{T}_{T}$ maps Tele-15 measurements into $\mathcal{F}_{A}$, allowing the two point clouds to be combined in the Avia reference frame.

\subsection{Rail-Constrained LiDAR--Camera Initialisation}\label{subsec:rail_coarse_calibration}
Rail-constrained initialisation assumes a locally straight track section observed by both modalities under stationary conditions. ImageSAM and PointSAM segment the two rails in the undistorted image and Avia-frame point cloud, respectively; these segmentation stages use SAM~3~\cite{carion2026sam} and Point-SAM~\cite{zhou2024point}. The inner boundaries are fitted as image and three-dimensional lines, with the nominal gauge $g=1.435~\mathrm{m}$ providing the metric prior for the standard-gauge setting considered here.

Let $\mathbf{K}^{u}$ denote the undistorted camera intrinsics and $f_x^{u}$ the horizontal focal length. At image row $v_i$, the fitted inner edges intersect at $(u_{l,i},v_i)$ and $(u_{r,i},v_i)$, where $u_{r,i}>u_{l,i}$. Approximating these intersections as a physical cross-track pair with equal depth and separation $g$ parallel to the camera's $X$-axis gives
\begin{equation}
\widehat{Z}_{i}=\frac{f_x^{u}g}{u_{r,i}-u_{l,i}}.
\label{eq:rail_depth_reconstruction}
\end{equation}
The approximate camera-frame points are reconstructed as
\begin{equation}
\widehat{\mathbf{q}}_{a,i}^{C}=\widehat{Z}_{i}(\mathbf{K}^{u})^{-1}\begin{bmatrix}u_{a,i}&v_i&1\end{bmatrix}^{\mathsf{T}},\quad a\in\{l,r\}.
\label{eq:rail_backprojection}
\end{equation}

Uniform samples from the fitted rail lines in both frames are registered using GICP~\cite{segal2009generalized}, implemented with \texttt{small\_gicp}~\cite{9560835}. For an Avia-frame point $\mathbf{p}_{i}^{A}$ and its camera-frame correspondence $\mathbf{s}_{j}^{C}$, define $\mathbf{r}_{ij}=\mathbf{R}\mathbf{p}_{i}^{A}+\mathbf{t}-\mathbf{s}_{j}^{C}$. The transformation is estimated by minimising
\begin{equation}
\begin{aligned}
E_{\mathrm{rail}}(\mathbf{R},\mathbf{t})&=\sum_{(i,j)\in\mathcal{M}}\mathbf{r}_{ij}^{\mathsf{T}}\mathbf{\Sigma}_{ij}^{-1}\mathbf{r}_{ij},\\
\mathbf{\Sigma}_{ij}&=\mathbf{C}_{j}^{C}+\mathbf{R}\mathbf{C}_{i}^{A}\mathbf{R}^{\mathsf{T}},
\end{aligned}
\label{eq:rail_coarse_registration}
\end{equation}
where $\mathbf{C}_{i}^{A}$ and $\mathbf{C}_{j}^{C}$ are regularised local covariance matrices, and $\mathcal{M}$ contains the nearest-neighbour correspondences updated during optimisation. The resulting ${}^{C}\mathbf{T}_{A,\mathrm{coarse}}$ maps Avia measurements into each camera frame.

The gauge-based reconstruction provides an approximate metric initialisation, subject to the equal-depth assumption and rail-boundary fitting errors. Ideal parallel rails do not constrain translation along the track direction; finite sampling or extending fitted segments does not supply an independent physical constraint on this component. The estimate therefore initialises LightCalibNet, which incorporates additional scene features for refinement. This rail-based initialisation is distinguished from the synthetic perturbations used to initialise the public-dataset refinement experiments.

\subsection{Lightweight Extrinsic Refinement Model}\label{subsec:fine_calibration}
\begin{figure*}[t]
\centering
\includegraphics[width=\textwidth]{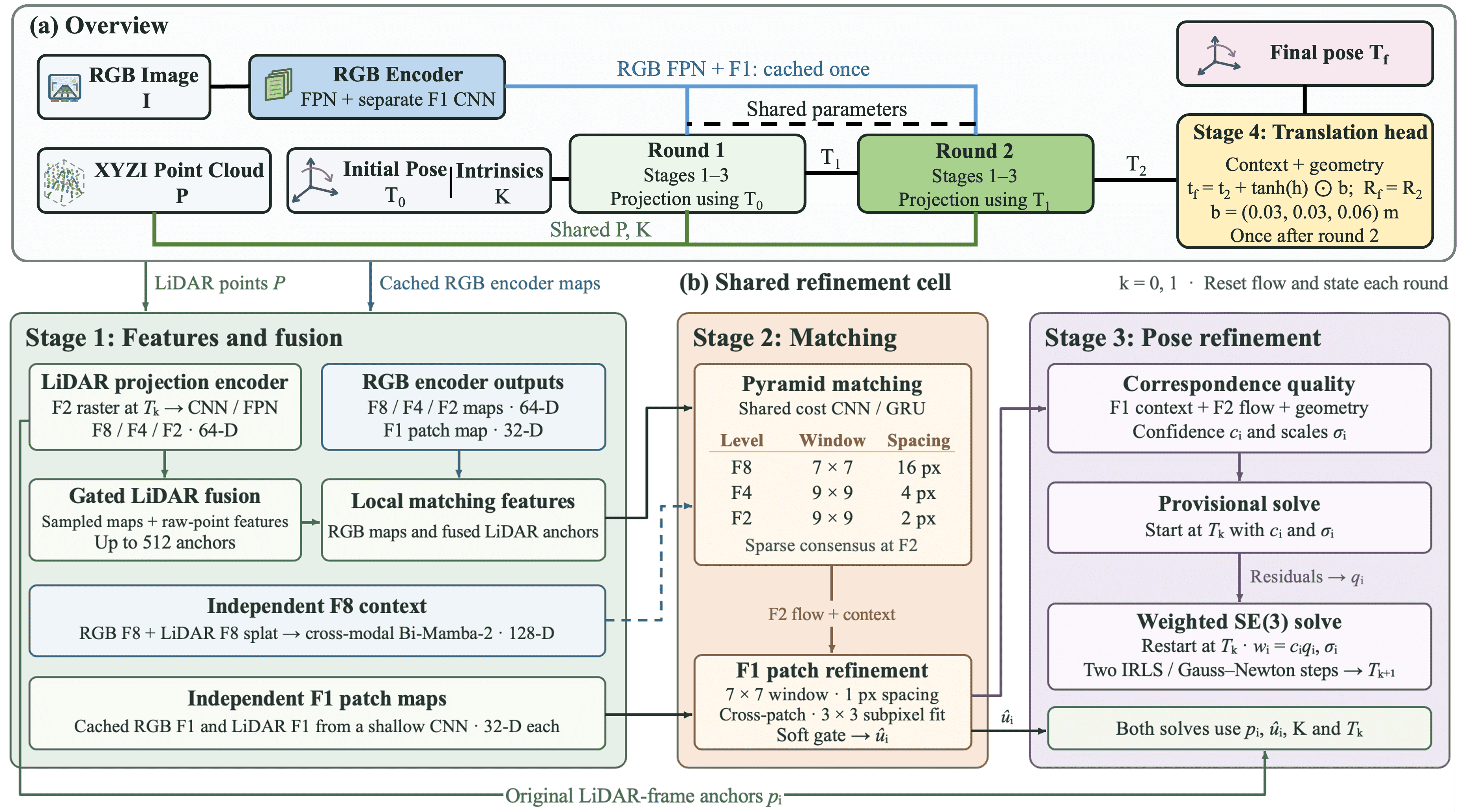}
\caption{LightCalibNet architecture. (a) Two shared refinement rounds with cached RGB features, followed by a bounded translation head. (b) Feature fusion, multiscale matching, and geometric refinement, with independent $F_8$ context and $F_1$ branches. Both geometric solves start from $\mathbf{T}_k$. Green paths carry LiDAR geometry; blue dashed paths supply global context.}
\label{fig:lightcalibnet_architecture}
\end{figure*}

LightCalibNet refines an initial LiDAR-to-camera transformation $\mathbf{T}_0$ from an RGB image $I$, an XYZI point cloud $\mathcal{P}$, and the processed-image intrinsics $\mathbf{K}$. As shown in Fig.~\ref{fig:lightcalibnet_architecture}, two refinement rounds share parameters, followed by a translation head executed once. RGB features are computed once and cached. Each round reprojects the cloud, reselects anchors, and updates correspondences. Projection and feature sampling follow a consistent pixel convention after image preprocessing.

At round $k\in\{0,1\}$, the current pose $\mathbf{T}_k=[\mathbf{R}_k\mid\mathbf{t}_k]$ projects each input point as
\begin{equation}
\mathbf{u}_i^{(k)}=\pi\!\left[\mathbf{K}(\mathbf{R}_k\mathbf{p}_i+\mathbf{t}_k)\right],
\label{eq:lightcalib_projection}
\end{equation}
where $\mathbf{p}_i$ is expressed in the original LiDAR frame and $\pi(\cdot)$ denotes perspective division for a rectified or undistorted image. The main LiDAR branch uses an $F_2$ raster containing logarithmic depth, inverse depth, intensity, two camera-ray coordinates, and occupancy; $F_s$ denotes image stride $s$. Pixel conflicts retain the nearest point. Up to 512 valid visible anchors are selected for spatial and depth coverage, preserving their original coordinates and indices.

Stage~1 extracts 64-dimensional RGB and LiDAR pyramid features using CNN/FPN encoders with scSE~\cite{roy2018scse} and bidirectional Mamba-2~\cite{dao2024mamba2}. An MLP/scSE/Mamba-2 branch encodes raw-point neighbourhoods at two scales. Its descriptors are fused with projected anchor features:
\begin{equation}
\mathbf{f}_i^{s}=(1-\alpha_i^{s})\mathbf{f}_{i,\mathrm{proj}}^{s}+\alpha_i^{s}\mathbf{f}_{i,\mathrm{raw}},\quad s\in\{8,4,2\},
\label{eq:lightcalib_fusion}
\end{equation}
with $\alpha_i^{s}$ bounded by 0.25 at $F_8$ and 0.5 at $F_4/F_2$. An independent global branch combines cached RGB $F_8$ features with a separate LiDAR $F_8$ splat/CNN projection. Cross-modal Mamba-2 processes $8\times24$ grids to produce a 128-dimensional matching context. Independent shallow CNNs provide 32-dimensional $F_1$ features from RGB images and full-resolution LiDAR rasters. LiDAR features are recomputed at each round; $F_{16}$ supplies FPN context only.

Stage~2 matches features successively at $F_8$, $F_4$, $F_2$, and $F_1$, resetting flow and recurrent state at each round. Candidate windows are $7\times7$, $9\times9$, $9\times9$, and $7\times7$, with spacings of 16, 4, 2, and 1 input-image pixels. The first three scales share a cost CNN and GRU, with sparse consensus at $F_2$. The $F_1$ step uses cross-shaped patch correlations, $3\times3$ subpixel estimation, and a soft acceptance gate to refine matched image locations.

Stage~3 predicts correspondence confidence $c_i$ and directional residual scales $\boldsymbol{\sigma}_i=(\sigma_{x,i},\sigma_{y,i})$. A provisional solve uses these outputs to obtain residual-based consistency factors $q_i$, giving
\begin{equation}
w_i=c_iq_i.
\label{eq:lightcalib_consistency_weight}
\end{equation}
Both the provisional and final weighted solves start from $\mathbf{T}_k$ and use original LiDAR anchors and matched image locations $\hat{\mathbf{u}}_i$. The final solve produces $\mathbf{T}_{k+1}$ through two IRLS Gauss--Newton steps. At inner iteration $\ell$, the residual and its linearisation are
\begin{equation}
\begin{aligned}
\mathbf{e}_i(\mathbf{T})&=\pi\!\left[\mathbf{K}(\mathbf{R}\mathbf{p}_i+\mathbf{t})\right]-\hat{\mathbf{u}}_i,\\
\mathbf{r}_i^{(\ell)}(\delta\boldsymbol{\xi})&=\mathbf{e}_i^{(\ell)}+\mathbf{J}_i^{(\ell)}\delta\boldsymbol{\xi},
\end{aligned}
\label{eq:lightcalib_linearisation}
\end{equation}
where $\mathbf{e}_i^{(\ell)}=\mathbf{e}_i(\mathbf{T}^{(\ell)})$ and $\mathbf{J}_i^{(\ell)}$ is the Jacobian under a left-multiplicative SE(3) increment. Starting from $\mathbf{T}^{(0)}=\mathbf{T}_k$, the update is obtained by
\begin{equation}
\delta\boldsymbol{\xi}^{(\ell)}=\operatorname*{arg\,min}_{\delta\boldsymbol{\xi}}\sum_i\bigl(\mathbf{r}_i^{(\ell)}\bigr)^{\mathsf{T}}\mathbf{W}_i^{(\ell)}\mathbf{r}_i^{(\ell)}.
\label{eq:lightcalib_pose}
\end{equation}
The weights combine $w_i$, robust weights from unwhitened pixel residuals, and inverse squared directional scales. The scales are lower-bounded before inversion. The $6\times6$ normal equations are solved in double precision, with a Cholesky-based validity check and bounded pose increments. Accepted updates follow $\mathbf{T}^{(\ell+1)}=\exp((\delta\boldsymbol{\xi}^{(\ell)})^{\wedge})\mathbf{T}^{(\ell)}$. The learned weights are not evaluated as calibrated error probabilities.

After the second round, Stage~4 aggregates matching context, reprojection residuals, and geometric statistics into $\mathbf{z}_2$ to predict $\mathbf{h}$. The final transformation $\mathbf{T}_{\mathrm{f}}=\mathbf{T}_{\mathrm{fine}}$ applies a bounded camera-frame translation correction:
\begin{equation}
\begin{aligned}
\Delta\mathbf{t}&=\tanh(\mathbf{h})\odot\mathbf{b},\\
\mathbf{t}_{\mathrm{f}}&=\mathbf{t}_2+\Delta\mathbf{t},\qquad\mathbf{R}_{\mathrm{f}}=\mathbf{R}_2,\\
\mathbf{b}&=(0.03,\,0.03,\,0.06)^{\mathsf{T}}~\mathrm{m},
\end{aligned}
\label{eq:lightcalib_translation_residual}
\end{equation}
where $\odot$ denotes elementwise multiplication. Rotation remains unchanged. LightCalibNet contains 1,647,822 registered parameters, including 1,633,678 trainable parameters, excluding rail-segmentation models. Dataset reference extrinsics provide supervision for matching, quality estimation, pose refinement, and translation correction, and define perturbed initialisations and evaluation targets. Inference requires only $I$, $\mathcal{P}$, $\mathbf{K}$, and $\mathbf{T}_0$. Repeated estimates may support monitoring of sensor mounting poses. 

\subsection{Multi-Sensor Coordinate Registration}\label{subsec:coordinate_registration}
For the two camera configurations, the camera-to-Avia transformations are obtained by inverting the refined extrinsics:
\begin{equation}
{}^{A}\mathbf{T}_{C_j}=\left({}^{C_j}\mathbf{T}_{A,\mathrm{fine}}\right)^{-1},\qquad j\in\{\mathrm{up},\mathrm{down}\}.
\label{eq:camera_to_reference}
\end{equation}
The embedded IMUs are registered using the nominal IMU-to-LiDAR transformations $\mathbf{M}_{A}$ and $\mathbf{M}_{T}$ derived from manufacturer-specified offsets and axis definitions:
\begin{equation}
\begin{aligned}
{}^{A}\mathbf{T}_{I_A}&=\mathbf{M}_{A},\\
{}^{A}\mathbf{T}_{I_T}&={}^{A}\mathbf{T}_{T}\mathbf{M}_{T}.
\end{aligned}
\label{eq:embedded_imu_registration}
\end{equation}
The translation blocks locate the IMU measurement centres, while the rotation blocks re-express angular velocity and specific force along the Avia axes; transferring acceleration to the Avia origin additionally requires rotational lever-arm compensation.

The SPAN-to-Avia transformation ${}^{A}\mathbf{T}_{S}$ is defined using measured mounting offsets and installed axis orientations. Here, $\mathcal{F}_{S}$ is the body-fixed frame associated with the processed SPAN pose. Receiver-applied position and attitude offsets are accounted for according to the output configuration~\cite{novatel2015spanoem6} to avoid duplicate corrections. When temporally associated SPAN poses are expressed in a common Cartesian frame $\mathcal{F}_{W}$, the corresponding Avia pose is obtained as
\begin{equation}
{}^{W}\mathbf{T}_{A}(t)={}^{W}\mathbf{T}_{S}(t)\left({}^{A}\mathbf{T}_{S}\right)^{-1}.
\label{eq:span_to_avia_pose}
\end{equation}
For the G60 antenna, the lever arm $\boldsymbol{\ell}_{G}^{A}$ points from the Avia origin to the antenna reference point and is expressed in $\mathcal{F}_{A}$. Its position is transferred to the Avia origin by
\begin{equation}
\mathbf{p}_{A}^{W}(t)=\mathbf{p}_{G}^{W}(t)-{}^{W}\mathbf{R}_{A}(t)\boldsymbol{\ell}_{G}^{A},
\label{eq:g60_lever_arm}
\end{equation}
where ${}^{W}\mathbf{R}_{A}(t)$ is the Avia attitude, obtainable from the registered SPAN attitude. The antenna lever arm specifies a reference-point offset and does not by itself define a complete sensor orientation. For sensor frames with defined rigid-body transformations to $\mathcal{F}_{A}$, the relative transformation is
\begin{equation}
{}^{a}\mathbf{T}_{b}=\left({}^{A}\mathbf{T}_{a}\right)^{-1}{}^{A}\mathbf{T}_{b}.
\label{eq:all_sensor_transform_composition}
\end{equation}
\section{Experimental Evaluation}\label{sec:experiments}
The experiments evaluate spatial calibration on public datasets and multisensor integration in a railway field deployment. Public-dataset evaluation examines rail-based initialisation, lightweight extrinsic refinement, and the complete calibration workflow. Field evaluation characterises clock diagnostics, timestamp association, and qualitative spatial registration.

\subsection{Evaluation of Spatial Calibration Methods}\label{subsec:spatial_calibration_evaluation}
On OSDaR23~\cite{tagiew2023osdar23}, rail-based coarse calibration was evaluated on all 1,076 frames in the coarse-calibration test set. The LightCalibNet refinement test set comprised 150 synchronised multisensor frames, each providing three camera--LiDAR pairs, for a total of 450 pairs. The complete coarse-to-fine workflow was assessed separately on 150 \texttt{rgb\_center}--LiDAR pairs, using the rail-based estimate to initialise refinement. LightCalibNet was also evaluated on 4,788 image--LiDAR pairs from KITTI~\cite{geiger2013vision}. Table~\ref{tab:comparison} compares the refinement results with those of the baseline methods.

For the refinement experiments on KITTI and OSDaR23, each initial LiDAR--camera transformation was generated by perturbing the reference extrinsics. The same perturbation distribution was used for LightCalibNet on both datasets. The three translation components were sampled independently and uniformly over $[-0.5,\,0.5]$~m, and the three rotation-vector components were sampled independently and uniformly over $[-5^{\circ},\,5^{\circ}]$. The rotation vector $\boldsymbol{\phi}$ was then expressed in radians and mapped to a rotation matrix via the exponential map,
\begin{equation}
\begin{aligned}
\Delta t_a &\overset{\mathrm{i.i.d.}}{\sim} U[-0.5,\,0.5]~\mathrm{m}, \\
\phi_a &\overset{\mathrm{i.i.d.}}{\sim}
U\!\left[-\frac{\pi}{36},\,\frac{\pi}{36}\right], \\
\mathbf{R}_{\Delta} &= \exp\!\left([\boldsymbol{\phi}]_{\times}\right),
\qquad a \in \{x,y,z\},
\end{aligned}
\label{eq:experimental_perturbation}
\end{equation}
where $[\boldsymbol{\phi}]_{\times}$ is the skew-symmetric matrix associated with $\boldsymbol{\phi}$. The stated bounds apply to the individual components of the perturbation.

All calibration errors were computed relative to the supplied dataset reference extrinsics. For an estimated transformation $[\widehat{\mathbf{R}}_i\mid\widehat{\mathbf{t}}_i]$ and reference transformation $[\mathbf{R}_i^{\mathrm{ref}}\mid\mathbf{t}_i^{\mathrm{ref}}]$, the relative rotation, translation-$\ell_2$ error, and rotation-geodesic error are defined as
\begin{equation}
\begin{aligned}
\mathbf{R}_{e,i}
&=\widehat{\mathbf{R}}_i(\mathbf{R}_i^{\mathrm{ref}})^{\mathsf T},\\
e_{t,i}^{\ell_2}
&=\left\|\widehat{\mathbf{t}}_i-\mathbf{t}_i^{\mathrm{ref}}\right\|_2,\\
e_{R,i}^{\mathrm{geo}}
&=\arccos\!\left(
\operatorname{clip}\!\left[
\frac{\operatorname{tr}(\mathbf{R}_{e,i})-1}{2},-1,1
\right]\right).
\end{aligned}
\label{eq:experimental_pose_errors}
\end{equation}
Rotation angles are reported in degrees. Translation-component MAEs are the mean absolute errors of the $x$, $y$, and $z$ components. Relative-Euler MAEs are obtained by decomposing $\mathbf{R}_{e,i}$ using the extrinsic $XYZ$ convention and averaging the absolute roll, pitch, and yaw components separately. The mean component MAEs in Table~\ref{tab:comparison} are the averages of the three corresponding component MAEs. They are distinct from the mean translation-$\ell_2$ and rotation-geodesic errors reported for coarse calibration and the complete workflow.

\subsubsection{Coarse Extrinsic Calibration}\label{subsec:coarse_calibration_evaluation}
Coarse extrinsic calibration was evaluated on all 1,076 frames in the OSDaR23 coarse-calibration test set. ImageSAM and PointSAM used Meta SAM~3~\cite{carion2026sam} and Point-SAM ViT-L~\cite{zhou2024point}, respectively. GICP aligned the rail geometry reconstructed from the image with the rail points extracted from the LiDAR scan. The resulting transformations were compared with the dataset reference extrinsics.

The mean and median translation-$\ell_2$ errors were 34.95 and 28.31~cm, respectively, while the corresponding rotation-geodesic errors were $1.507^{\circ}$ and $1.233^{\circ}$. Table~\ref{tab:coarse_calibration_results} reports the component-wise MAEs. The largest translation-component error occurred along the $X$ axis, and the largest relative-Euler error occurred in pitch. These residual errors motivate the subsequent extrinsic refinement stage.

\begin{table}[!t]
\centering
\caption{Component-wise MAEs of GICP coarse calibration on the 1,076-frame OSDaR23 coarse-calibration test set.}
\label{tab:coarse_calibration_results}
\footnotesize
\setlength{\tabcolsep}{4pt}
\renewcommand{\arraystretch}{1.10}
\begin{tabular*}{\columnwidth}{@{\extracolsep{\fill}}lrlr@{}}
\toprule
Axis & MAE (cm) & Angle & MAE ($^{\circ}$) \\
\midrule
$X$ & 26.5813 & Roll  & 0.47483 \\
$Y$ & 15.5141 & Pitch & 1.12197 \\
$Z$ & 7.8382  & Yaw   & 0.55080 \\
\bottomrule
\end{tabular*}
\end{table}

\subsubsection{LightCalibNet Refinement}\label{subsec:fine_calibration_evaluation}
Table~\ref{tab:comparison} compares LightCalibNet with the baseline methods under the stated perturbation distribution. On KITTI, LightCalibNet achieved the lowest mean translation-component MAE of 0.57~cm, approximately 32.6\% lower than the 0.84~cm reported for CalibFormer-8$\times$. It also achieved the lowest translation MAEs along the $X$ and $Z$ axes (0.53 and 0.60~cm, respectively) and the lowest pitch MAE ($0.03^\circ$). Its mean relative-Euler MAE was $0.04^\circ$, compared with $0.03^\circ$ for BEVCalib.

On OSDaR23, LightCalibNet achieved the lowest mean translation-component MAE of 1.72~cm, compared with 2.22~cm for BEVCalib, representing an approximately 22.5\% reduction. LightCalibNet achieved the lowest $Y$-axis translation, roll, and yaw MAEs among the compared methods. Its mean relative-Euler MAE was $0.09^{\circ}$, whereas BEVCalib achieved $0.06^{\circ}$. The results therefore show improved translation refinement for LightCalibNet in this evaluation, while BEVCalib retains a lower mean relative-Euler error.

LightCalibNet contains 1,647,822 registered parameters, including 1,633,678 trainable parameters. Its approximately 1.65~M parameters constitute the smallest model size among the configurations compared in Table~\ref{tab:comparison}. This count covers the refinement network and excludes the segmentation models used for rail extraction.

\begin{table*}[!t]
\centering
\caption{Quantitative calibration results on KITTI and OSDaR23.}
\label{tab:comparison}
\footnotesize
\setlength{\tabcolsep}{2.0pt}
\renewcommand{\arraystretch}{1.13}
\begin{tabular*}{\textwidth}{@{\extracolsep{\fill}}ccl*{9}{r}@{}}
\toprule
\multirow{2}{*}{\shortstack{Initial perturbation\\(Trans., Rot.)}} &
\multirow{2}{*}{Dataset} &
\multirow{2}{*}{Model} &
\multirow{2}{*}{\shortstack{Params.\\(M)$\downarrow$}} &
\multicolumn{4}{c}{\shortstack{Translation-component\\MAE (cm)$\downarrow$}} &
\multicolumn{4}{c}{\shortstack{Relative-Euler\\MAE ($^{\circ}$)$\downarrow$}} \\
\cmidrule(lr){5-8}\cmidrule(lr){9-12}
 & & & & Mean & $X$ & $Y$ & $Z$
 & Mean & Roll & Pitch & Yaw \\
\midrule
\multirow{15}{*}{\shortstack{$\pm0.5$~m\\$\pm5^{\circ}$}}
 & \multirow{10}{*}{KITTI}
 & LCCNet~\cite{lv2021lccnet}
 & 69.99 & 1.67 & 1.67 & 1.32 & 2.03
 & 0.16 & 0.06 & 0.31 & 0.11 \\
 & & CalibDepth~\cite{10161575}
 & 43.00 & 0.92 & 1.00 & 0.57 & 1.19
 & 0.16 & 0.04 & 0.06 & 0.39 \\
 & & MRCNet~\cite{10308709}
 & 76.75 & 0.90 & 0.81 & 0.61 & 1.26
 & 0.11 & 0.04 & 0.23 & 0.07 \\
 & & CalibFormer-4$\times$~\cite{10610018}
 & 50.09 & 0.88 & 0.76 & 0.60 & 1.26
 & 0.06 & 0.02 & 0.10 & 0.04 \\
 & & CalibFormer-8$\times$~\cite{10610018}
 & 51.37 & 0.84 & 0.68 & 0.64 & 1.19
 & 0.06 & 0.02 & 0.11 & 0.04 \\
 & & CalibAnything~\cite{10610983}
 & 312.34 & 5.63 & 5.60 & 5.00 & 6.30
 & 0.17 & 0.19 & 0.17 & 0.16 \\
 & & Koide3~\cite{10160691}
 & 13.32 & 11.60 & 6.90 & 12.20 & 15.70
 & 0.31 & 0.36 & 0.23 & 0.35 \\
 & & BEVCalib~\cite{bevcalib}
 & 47.44 & 1.25 & 1.78 & \textbf{0.29} & 1.67
 & \textbf{0.03} & \textbf{0.01} & 0.05 & \textbf{0.03} \\
 & & CMRNext~\cite{10908048}
 & 6.46 & 3.29 & 3.28 & 1.65 & 4.95
 & 0.09 & 0.07 & 0.11 & 0.09 \\
 & & LightCalibNet
 & \textbf{1.65} & \textbf{0.57} & \textbf{0.53} & 0.57 & \textbf{0.69}
 & 0.04 & 0.04 & \textbf{0.03} & 0.05 \\
\cmidrule(lr){2-12}
 & \multirow{5}{*}{OSDaR23}
 & LCCNet~\cite{lv2021lccnet}
 & 69.99 & 5.33 & 5.27 & 5.92 & 4.81
 & 0.28 & 0.20 & 0.24 & 0.40 \\
 & & CMRNext~\cite{10908048}
 & 6.46 & 12.52 & 7.39 & 3.70 & 26.47
 & 0.28 & 0.11 & 0.17 & 0.57 \\
 & & CalibFormer-8$\times$~\cite{10610018}
 & 51.37 & 5.16 & 5.38 & 5.10 & 5.00
 & 0.38 & 0.29 & 0.34 & 0.50 \\
 & & BEVCalib~\cite{bevcalib}
 & 47.44 & 2.22 & \textbf{0.85} & 5.11 & \textbf{0.71}
 & \textbf{0.06} & 0.07 & \textbf{0.04} & 0.07 \\
 & & LightCalibNet
 & \textbf{1.65} & \textbf{1.72} & 1.47 & \textbf{1.49} & 2.18
 & 0.09 & \textbf{0.05} & 0.14 & \textbf{0.06} \\
\bottomrule
\end{tabular*}
\par\vspace{3pt}
\parbox{\textwidth}{\footnotesize Bold indicates the lowest value in each column for each dataset. Mean denotes the average of the three component MAEs. Component averages and individual MAEs are rounded independently. These metrics are distinct from translation-$\ell_2$ and rotation-geodesic errors.}
\end{table*}

\subsubsection{Fixed-Weight Component Ablation}\label{subsubsec:lightcalib_ablation}
All configurations were evaluated without retraining using the checkpoint with the best validation performance on each dataset. The epoch~42 checkpoint was used for the 4,788 KITTI test pairs and the epoch~50 checkpoint for the 450 OSDaR23 pairs from 150 synchronised frames. Mean absolute error (MAE) was computed across test pairs for each of the six calibration components. Translation MAE is the mean of the $x$-, $y$- and $z$-axis MAEs in centimetres. Rotation MAE is the mean of the roll, yaw and pitch MAEs in degrees. For each pair, the angular errors were obtained by decomposing the relative rotation $\widehat{\mathbf{R}}_i(\mathbf{R}_i^{\mathrm{ref}})^{\mathsf{T}}$ as $\mathbf{R}_z(\mathrm{yaw})\mathbf{R}_y(\mathrm{pitch})\mathbf{R}_x(\mathrm{roll})$.

\begin{table}[t]
\centering
\caption{Component-averaged MAEs for the fixed-weight ablations. The full model uses two refinement rounds with a terminal translation head. $\Delta$MAE denotes the difference from the full model, calculated before rounding.}
\label{tab:lightcalib_fixed_weight}
\footnotesize
\setlength{\tabcolsep}{3pt}
\renewcommand{\arraystretch}{1.12}
\begin{tabular}{@{}lrrrr@{}}
\hline
 & \multicolumn{2}{c}{Translation (cm)}
 & \multicolumn{2}{c}{Rotation ($^\circ$)} \\
\cline{2-3}\cline{4-5}
Configuration & MAE & $\Delta$MAE & MAE & $\Delta$MAE \\
\hline
\multicolumn{5}{@{}l}{\textit{KITTI}} \\
Full model                      & $0.57$  & ---      & $0.04$ & ---     \\
One round, with head            & $1.83$  & $+1.26$  & $0.08$ & $+0.04$ \\
One round, without head         & $1.70$  & $+1.14$  & $0.08$ & $+0.04$ \\
No raw-point auxiliary features & $23.21$ & $+22.64$ & $1.08$ & $+1.04$ \\
Fixed fusion weights            & $4.60$  & $+4.03$  & $0.17$ & $+0.13$ \\
Residual scales fixed at 1~px   & $0.60$  & $+0.03$  & $0.05$ & $+0.00$ \\
\hline
\multicolumn{5}{@{}l}{\textit{OSDaR23}} \\
Full model                      & $1.72$   & ---       & $0.09$ & ---     \\
One round, with head            & $7.61$   & $+5.89$   & $0.37$ & $+0.28$ \\
One round, without head         & $7.52$   & $+5.80$   & $0.37$ & $+0.28$ \\
No raw-point auxiliary features & $123.35$ & $+121.64$ & $2.83$ & $+2.74$ \\
Fixed fusion weights            & $73.42$  & $+71.71$  & $1.27$ & $+1.18$ \\
Residual scales fixed at 1~px   & $1.83$   & $+0.11$   & $0.09$ & $+0.00$ \\
\hline
\end{tabular}
\end{table}

With the terminal translation head enabled, the second round of reprojection, matching and pose estimation reduced translation MAE from 1.83 to 0.57~cm and rotation MAE from $0.08^\circ$ to $0.04^\circ$ on KITTI (Table~\ref{tab:lightcalib_fixed_weight}). On OSDaR23, translation MAE fell from 7.61 to 1.72~cm and rotation MAE from $0.37^\circ$ to $0.09^\circ$.

Removing the raw-point auxiliary features produced the largest increase in both metrics on each dataset. In this configuration, pitch had the largest angular MAE, reaching $2.77^\circ$ on KITTI and $3.37^\circ$ on OSDaR23. Replacing the learned fusion weights with fixed weights increased translation and rotation MAE by 4.03~cm and $0.13^\circ$ on KITTI and by 71.71~cm and $1.18^\circ$ on OSDaR23. Fixing both directional residual scales at one pixel increased translation MAE by 0.03~cm on KITTI and 0.11~cm on OSDaR23. The increases in rotation MAE rounded to $+0.00^\circ$ on both datasets. The geometric solver returned a pose for every test pair in every configuration.

\subsubsection{Complete Calibration Workflow}\label{subsec:railway_spatial_calibration_evaluation}
The complete railway calibration workflow was evaluated using 150 \texttt{rgb\_center}--LiDAR input pairs from OSDaR23. Rail-based coarse calibration provided the initial extrinsic estimates, which were subsequently refined by LightCalibNet. Table~\ref{tab:railway_spatial_calibration_results} reports the coarse and refined errors relative to the dataset reference calibration. The mean translation-$\ell_2$ error decreased from 30.921 to 2.927~cm, and the mean rotation-geodesic error decreased from $1.45834^{\circ}$ to $0.12749^{\circ}$, corresponding to approximate reductions of 90.5\% and 91.3\%, respectively. These error statistics do not provide a separate estimate of the workflow success rate.

\begin{figure*}[!t]
\centering
\includegraphics[width=0.95\textwidth]{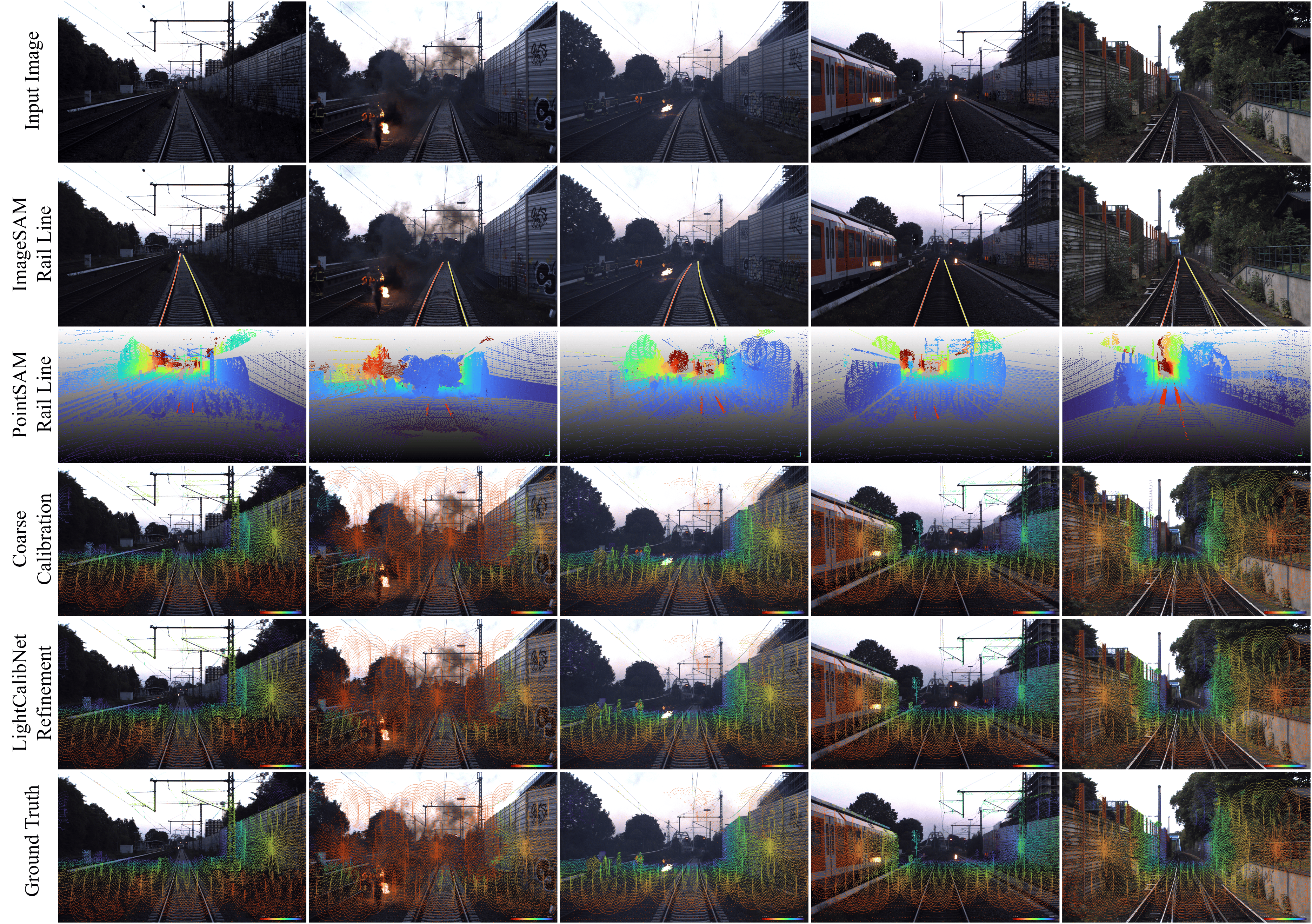}
\caption{Qualitative railway calibration results on OSDaR23. Columns from left to right correspond to sequences~3.1 (frame~0), 3.2 (frame~344), 3.3 (frame~65), 3.4 (frame~92), and~17.1 (frame~71). Rows show the input image, ImageSAM rail lines, PointSAM rail lines, coarse-calibration projection, LightCalibNet-refined projection, and projection using the dataset reference calibration.}
\label{fig:coarse_calibration_visualization}
\end{figure*}

Fig.~\ref{fig:coarse_calibration_visualization} presents five selected examples from sequences~3.1--3.4 and~17.1. The rows show the input image, rail extraction in the image and point cloud, and full-cloud projections obtained using the coarse, refined, and dataset reference extrinsics. The selected refined projections show closer agreement with the reference projections around the rails and surrounding structures.

\begin{table}[!t]
\centering
\caption{Coarse-to-fine calibration errors for the OSDaR23 centre-camera workflow.}
\label{tab:railway_spatial_calibration_results}
\footnotesize
\setlength{\tabcolsep}{3pt}
\renewcommand{\arraystretch}{1.10}
\begin{tabular*}{\columnwidth}{@{\extracolsep{\fill}}lrr@{}}
\toprule
Stage & \shortstack{Mean translation\\$\ell_2$ error (cm)} & \shortstack{Mean rotation\\geodesic error ($^{\circ}$)} \\
\midrule
Coarse & 30.921 & 1.45834 \\
Refined & \textbf{2.927} & \textbf{0.12749} \\
\bottomrule
\end{tabular*}
\end{table}

\subsection{Field Evaluation}\label{subsec:field_evaluation}

\subsubsection{Experimental Platform and Setup}
Field data were collected on a Dongfeng 10DD (DF10DD) locomotive hauling a coal freight train approximately 850~m in length along an approximately 15-km route containing open-track sections and culverts. The perception and SPAN navigation modules were rigidly mounted on the locomotive, with the Avia frame, $\mathcal{F}_{A}$, serving as the common spatial reference. Perception data were recorded on a Jetson AGX Orin, while SPAN navigation and inertial measurements were recorded on a laptop. Table~\ref{tab:onboard_devices} summarises the hardware specifications and acquisition settings.

Camera intrinsics were calibrated in the laboratory using a robotic arm and a checkerboard. Dual-LiDAR registration and LiDAR--camera calibration used stationary observations. The Tele-15 point cloud was registered to the Avia frame using GICP. LiDAR--camera calibration combined coarse initialisation based on the nominal rail gauge of 1.435~m with LightCalibNet refinement. The field assessment examines timing diagnostics, timestamp continuity and association, and qualitative spatial registration.

\begin{table}[!t]
\centering
\caption{Hardware specifications and acquisition settings.}
\label{tab:onboard_devices}
\footnotesize
\setlength{\tabcolsep}{3pt}
\renewcommand{\arraystretch}{1.10}
\begin{tabularx}{\columnwidth}{@{}
    >{\raggedright\arraybackslash}p{0.30\columnwidth}
    >{\raggedright\arraybackslash}X@{}}
\toprule
Device / Model & Specifications / Settings \\
\midrule
Livox Avia
& FoV $70.4^{\circ}\times77.2^{\circ}$; nominal range 190~m \\
Livox Tele-15
& FoV $14.5^{\circ}\times16.2^{\circ}$; nominal range 320~m \\
LUCID TRI054S-CC ($\times2$)
& $2880\times1860$~px; rolling shutter; 8-mm lenses; configured rate 10~Hz \\
G60 GNSS
& GNSS time reference; NMEA~0183 output \\
Jetson AGX Orin
& 64-GB RAM; Ubuntu~20.04; ROS Noetic \\
NovAtel SPAN
& OEM6 receiver with iIMU-FSAS; INS output up to 200~Hz \\
\bottomrule
\end{tabularx}
\end{table}

\subsubsection{Temporal Synchronisation and Association Evaluation}\label{subsec:temporal_evaluation}
\begin{figure}[!t]
\centering
\includegraphics[width=\columnwidth]{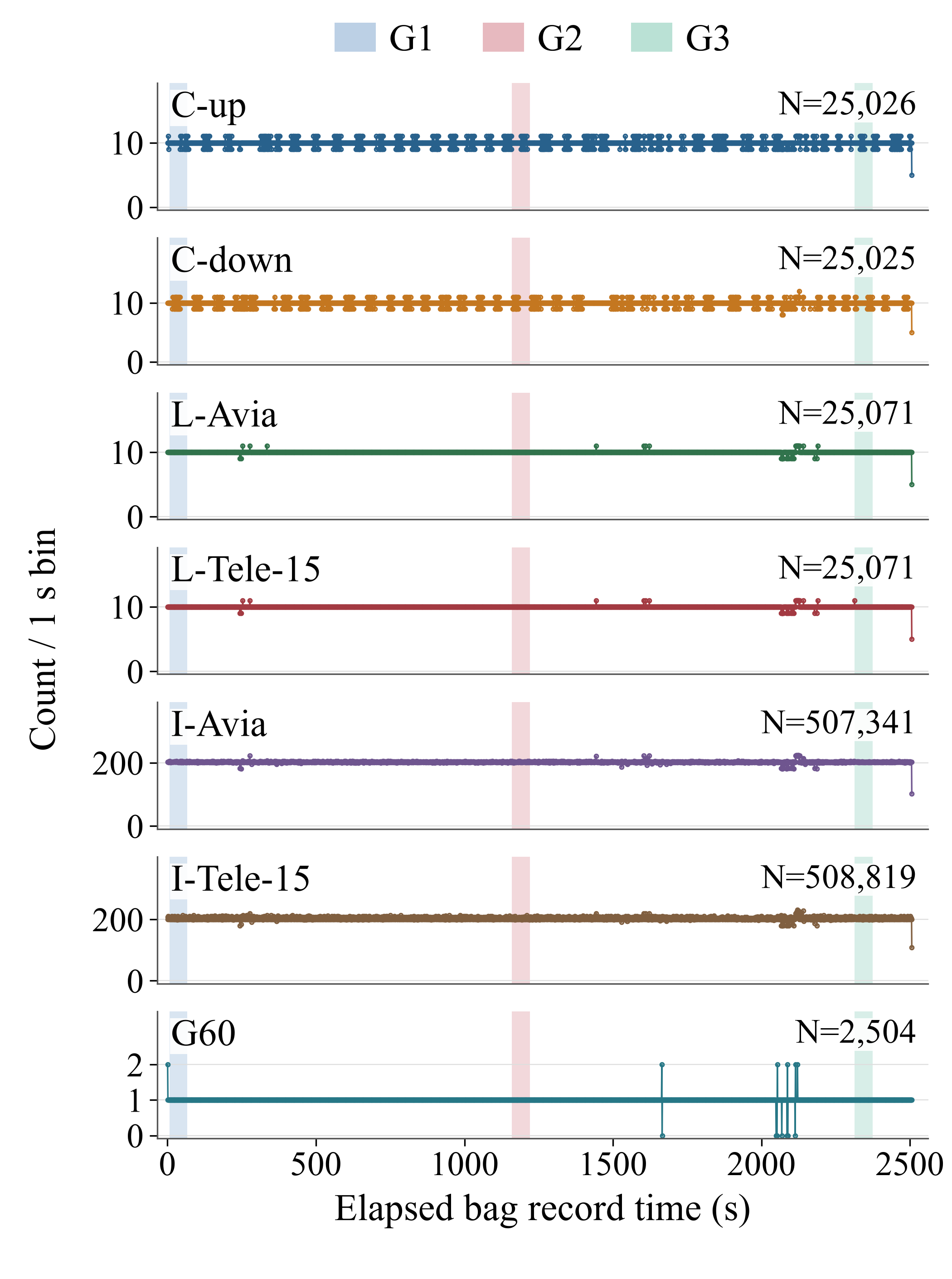}
\caption{Record counts in 1-s bins for the seven perception streams, shown against elapsed bag recording time. G60 counts represent measurement epochs after merging messages with identical epochs. Shaded regions mark G1 $[7,67)$, G2 $[1160,1220)$, and G3 $[2314,2374)$~s.}
\label{fig:perception_recorded_streams}
\end{figure}

The perception recording covered 2,506.51~s and comprised seven streams: the Avia and Tele-15 LiDARs ($L_1,L_2$), their respective IMUs ($I_1,I_2$), two cameras ($C_{\mathrm{up}},C_{\mathrm{down}}$), and the G60 GNSS receiver ($G$). G60 messages sharing the same measurement epoch were merged, yielding 2,504 epochs. The two IMU streams contained 1,016,160 recorded messages in total. Timestamp continuity and temporal association were evaluated within three non-overlapping 60-s intervals: G1 $[7,67)$, G2 $[1160,1220)$, and G3 $[2314,2374)$~s, measured from the start of bag recording. Fig.~\ref{fig:perception_recorded_streams} shows the stream counts and selected intervals, and Table~\ref{tab:temporal_association} summarises the full-record counts and association statistics.

GNSS timing reception was documented by UTC-tagged \texttt{gpsd} messages and PPS assertion events captured through \texttt{/dev/pps0}. The \texttt{chrony} service selected the GPS-labelled reference and reported a remaining system-clock correction of 2.060~ms and an RMS offset of 8.202~ms. Host-to-PHC tracking was monitored using \texttt{phc2sys}; the 26 available tracking-state offset estimates ranged from $-365$ to $+288$~ns. These summaries characterise host-clock discipline and host-to-PHC tracking over the corresponding diagnostic records.

After G60 epoch merging, no timestamp reversals or duplicate timestamps were observed within G1--G3, and no adjacent timestamp interval exceeded 1.5 times the corresponding full-recording median sampling period. Nearest-neighbour association used the recorded header timestamps without additional time shifts. With the Avia IMU ($I_1$) as the reference, the 95th percentile (P95) of the absolute timestamp difference was calculated for query timestamps within continuous valid reference-stream coverage.

Across G1--G3, the camera-to-Avia-IMU P95 differences ranged from 2.334 to 2.387~ms, and the LiDAR-to-Avia-IMU differences ranged from 2.264 to 2.399~ms. The corresponding Tele-15-IMU-to-Avia-IMU values were 2.270--2.453~ms. Camera-to-LiDAR association was evaluated separately and yielded P95 timestamp differences of 43.324--47.756~ms. Nearest-neighbour separation depends on the sampling intervals of the associated streams; for an ideal uniformly sampled 200-Hz reference, the half-period is 2.5~ms. The reported P95 values therefore describe record association within the selected intervals and do not independently establish physical acquisition synchrony or processing latency.

\begin{table}[!t]
\centering
\caption{Perception message counts and association with the Avia IMU.}
\label{tab:temporal_association}
\footnotesize
\setlength{\tabcolsep}{2pt}
\renewcommand{\arraystretch}{1.10}
\begin{tabular*}{\columnwidth}{@{\extracolsep{\fill}}lrrrr@{}}
\toprule
\multirow{2}{*}{Stream} &
\multirow{2}{*}{\shortstack{Full-record\\count}} &
\multicolumn{3}{c}{P95 difference (ms)} \\
\cmidrule(lr){3-5}
 & & G1 & G2 & G3 \\
\midrule
$L_1$ & 25,071 & 2.307 & 2.394 & 2.264 \\
$L_2$ & 25,071 & 2.281 & 2.399 & 2.268 \\
$C_{\mathrm{up}}$ & 25,026 & 2.334 & 2.364 & 2.377 \\
$C_{\mathrm{down}}$ & 25,025 & 2.378 & 2.353 & 2.387 \\
$I_1^{a}$ & 507,341 & 0.000 & 0.000 & 0.000 \\
$I_2^{T}$ & 508,819 & 2.453 & 2.270 & 2.450 \\
$G$ & 2504 & -- & -- & -- \\
\bottomrule
\end{tabular*}
\end{table}

\subsubsection{Qualitative Spatial Registration}\label{subsec:field_spatial_evaluation}
\begin{figure}[!ht]
\centering
\includegraphics[width=\columnwidth]{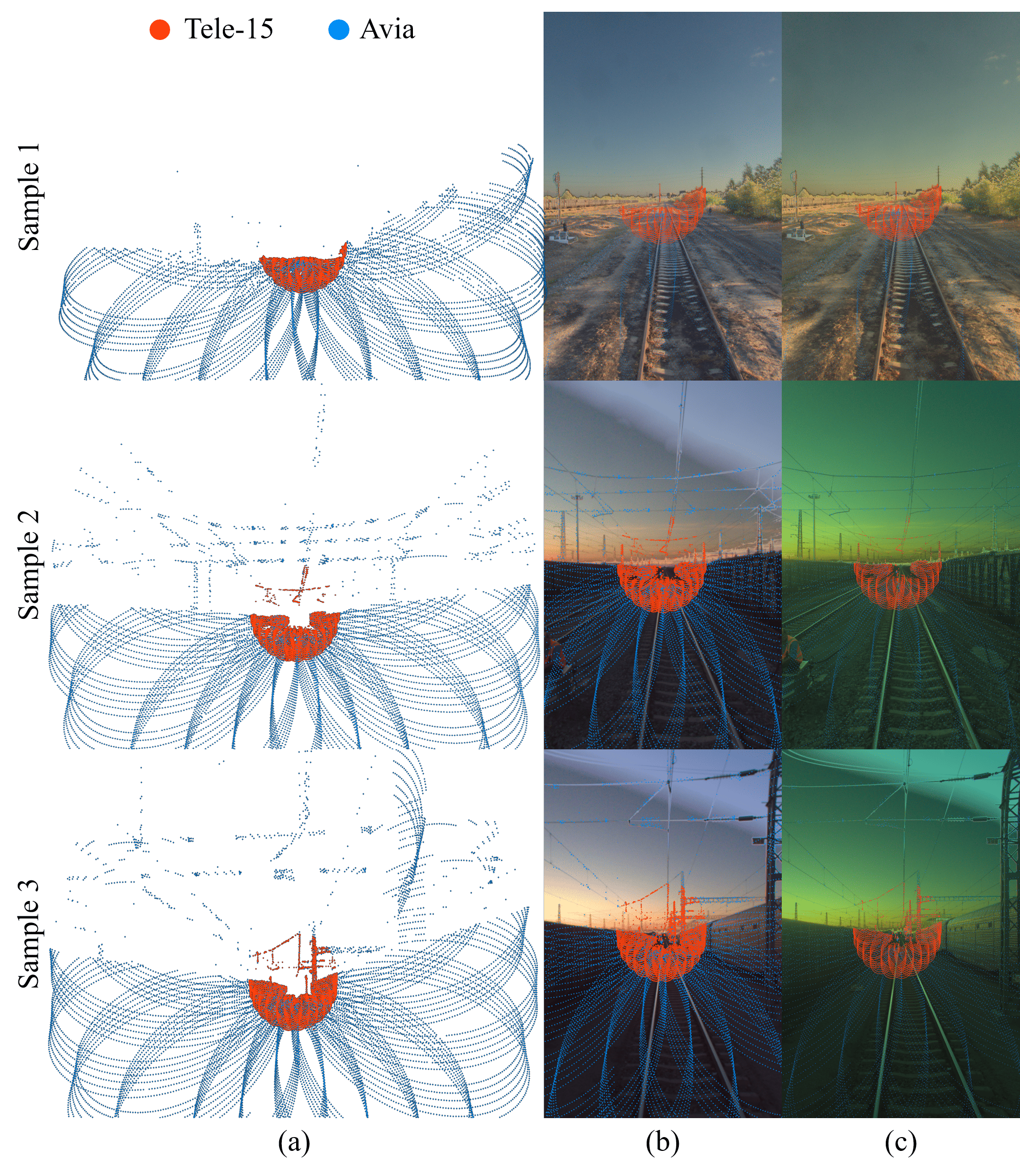}
\caption{Qualitative spatial registration of the onboard perception sensors. (a) Avia and Tele-15 point clouds expressed in the Avia frame. (b) LiDAR projection into the upper camera image. (c) LiDAR projection into the lower camera image. Camera images are undistorted using the calibrated intrinsics.}
\label{fig:field_spatial_registration}
\end{figure}

The Tele-15 point cloud was transformed into the Avia frame using the GICP extrinsic estimate, while camera registration used rail-gauge-based initialisation followed by LightCalibNet refinement. Fig.~\ref{fig:field_spatial_registration} presents the dual-LiDAR overlay and LiDAR projections into the upper and lower undistorted camera images. These views support qualitative inspection of geometric consistency around rails and other identifiable static structures within the perception module.

Installation-based relationships for the SPAN unit, G60 antenna, and embedded LiDAR IMUs complete the sensor coordinate chain. The displayed overlays assess the perception module and do not quantify the accuracy of navigation-sensor mounting transforms. More generally, the benchmark results quantify recovery relative to dataset reference calibrations, whereas the field results characterise timestamp association and qualitative spatial consistency. Absolute physical calibration accuracy and online sensor-displacement detection are not established by these experiments.

\section{Application}
Registered Avia and Tele-15 point clouds were combined with camera and IMU measurements to reconstruct a dense coloured map of the railway corridor. The Tele-15 scans were transformed into the Avia coordinate frame using the calibrated rigid extrinsics. FAST-LIVO2~\cite{10757429} integrated LiDAR, visual, and inertial observations for local motion estimation, while IMU-based motion compensation used estimated point acquisition times to account for motion during scanning. The compensated points were projected onto undistorted camera images through the calibrated camera--LiDAR extrinsics, and valid image observations supplied their RGB values.

To reduce accumulated drift, geometric constraints from revisited sections were incorporated into a pose graph. The optimised poses were then used to accumulate the compensated point clouds in a common world frame, followed by aggregation within 0.05~m voxels. This global correction updated the placement of individual observations while retaining their local geometry and image-derived colours.

\begin{figure*}[!ht]
    \centering
    \includegraphics[width=0.9\textwidth]{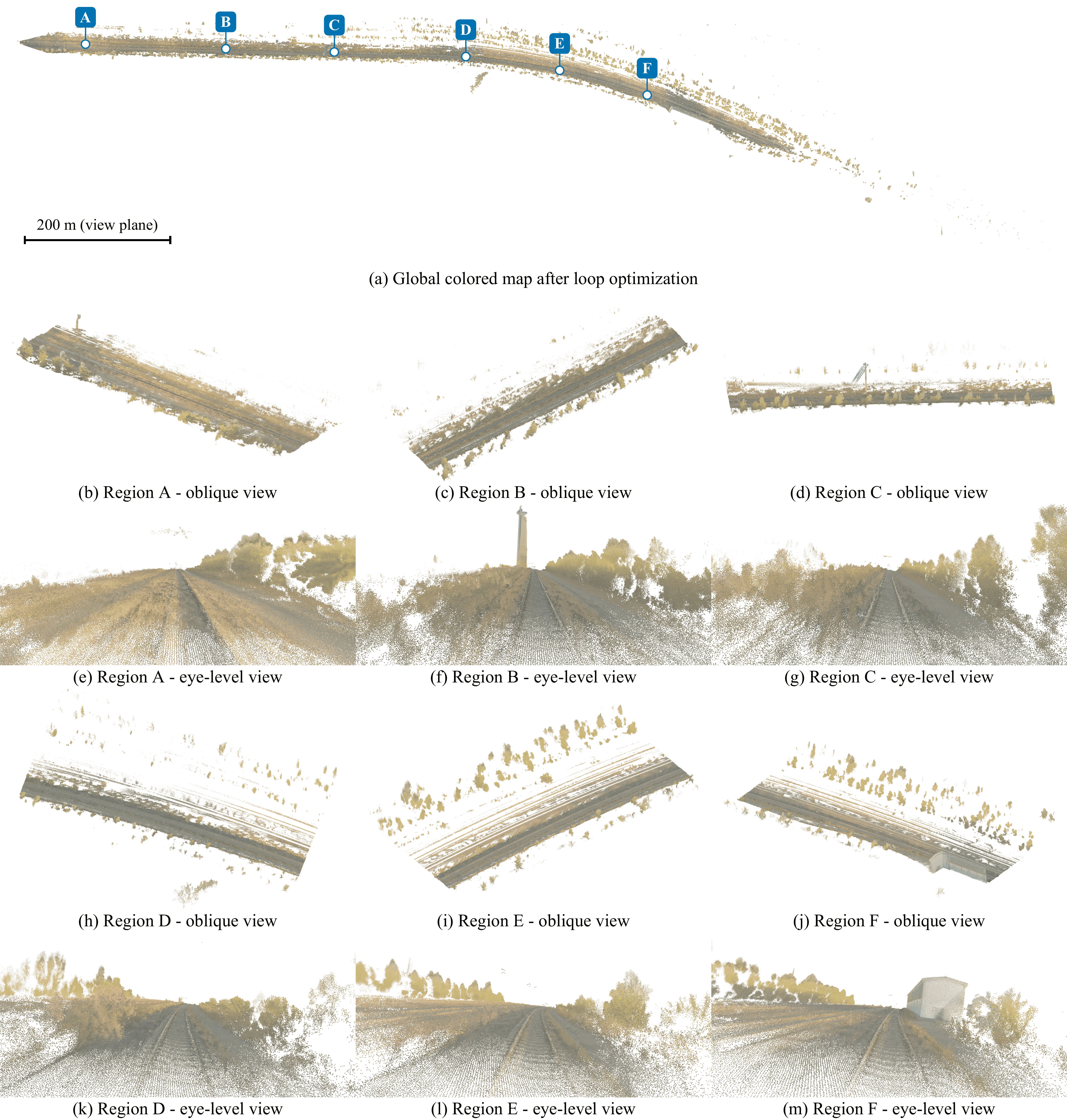}
    \caption{Dense camera--LiDAR--IMU mapping results: (a) global coloured map; (b)--(d) and (h)--(j) local oblique views; (e)--(g) and (k)--(m) corresponding virtual eye-level views.}
    \label{fig:application_dense_map}
\end{figure*}

Fig.~\ref{fig:application_dense_map} presents the map after geometric loop correction. The global view summarises the reconstructed corridor, while the paired oblique and virtual eye-level views at six locations show the rails, poles, vegetation, and trackside building.

\section{Conclusion}\label{sec:conclusion}
This paper presented a GNSS-referenced framework for spatiotemporal alignment and calibration of an onboard railway multisensor system. PTP clock synchronisation and timestamp-based data association support temporal alignment, while camera calibration, dual-LiDAR registration, and rail-based extrinsic initialisation establish the spatial relationships between sensors. LightCalibNet, with approximately 1.65 million parameters, refines LiDAR--camera extrinsics through multiscale cross-modal matching and confidence-weighted geometric optimisation.

Under initial perturbations of up to $0.5$~m per translation component and $5^{\circ}$ per rotation-vector component, LightCalibNet achieved mean translation-component MAEs of 0.57 and 1.72~cm on KITTI and OSDaR23, respectively, with corresponding mean relative-Euler MAEs of $0.04^{\circ}$ and $0.09^{\circ}$. Deployment on a heavy-haul locomotive along an approximately 15-km collection route enabled field evaluation of timestamp association over three 60-s intervals and qualitative assessment of spatial consistency.

The aligned measurements were further used for dense coloured mapping of the railway corridor. FAST-LIVO2 provided local LiDAR--visual--inertial motion estimates, while subsequent pose-graph optimisation incorporated geometric constraints from revisited sections. The resulting map visualisations demonstrate the use of the aligned measurements for railway corridor reconstruction. Future work will quantify trajectory and map accuracy under broader operating conditions and evaluate online monitoring of extrinsic consistency.

\bibliographystyle{IEEEtran}
\bibliography{IEEETIM}

\end{document}